\documentclass{article}

\usepackage{arxiv}

\usepackage[T1]{fontenc}
\usepackage{graphicx,cite,amsmath,xcolor,amssymb,mathrsfs,adjustbox,multirow,esvect,hyperref,makecell,xfrac,subcaption,comment,mathbbol,enumitem,xurl}
\usepackage{graphicx,cite,amsmath,xcolor,amssymb,mathrsfs,adjustbox,multirow,esvect,hyperref,makecell,xfrac,subcaption}
\usepackage[textwidth=3cm,textsize=tiny]{todonotes}

\usepackage{xspace, booktabs, arydshln}
\usepackage[ruled,vlined,linesnumbered]{algorithm2e}
\SetKwInput{KwInput}{Input}                
\SetKwInput{KwOutput}{Output}
\newcommand{\name}{\texttt{ADP}\xspace}
\newcommand{\myparagraph}[1]{\noindent\textbf{#1}}

\newcommand{\NS}{NS\xspace}
\newcommand{\ENS}{ENS\xspace}
\newcommand{\LAMP}{LAMP\xspace}
\newcommand{\OURS}{OURS\xspace}
\newcommand{\CleanNet}{InitNet\xspace}
\title{\name: Activation-Driven Neuron Pruning}

\author{
  Dario Lazzaro \\
  University of Genoa, Italy \\
  Sapienza University of Rome, Italy \\
  {\small ORCID: 0009-0007-5125-2290}
  \And
  Antonio Emanuele Cinà \\
  University of Genoa, Italy \\
  {\small ORCID: 0000-0003-3807-6417}
  \And
  Maura Pintor \\
  University of Cagliari, Italy \\
  {\small ORCID: 0000-0002-1944-2875}
  \AND
  Ambra Demontis \\
  University of Cagliari, Italy \\
  {\small ORCID: 0000-0001-9318-6913}
  \And
  Battista Biggio \\
  University of Cagliari, Italy \\
  {\small ORCID: 0000-0001-7752-509X}
  \And
  Fabio Roli \\
  University of Genoa, Italy \\
  University of Cagliari, Italy \\
  {\small ORCID: 0000-0003-4103-9190}
  \AND
  Marcello Pelillo \\
  Ca' Foscari University of Venice, Italy\\
  {\small ORCID: 0000-0001-8992-9243}
  \And
  Luca Oneto \\
  University of Genoa, Italy \\
  {\small ORCID: 0000-0002-8445-395X}
}

\begin{document}
\maketitle
\begin{abstract}
Pruning enables the deployment of deep neural networks on resource-constrained hardware by substantially reducing model size and inference latency.
Among existing approaches, sparsity-based pruning shows promise for removing neurons that contribute minimally, but insufficient control can lead to significant performance degradation.
To address this limitation, we introduce \name, an \texttt{A}ctivation-\texttt{D}riven Neuron \texttt{P}runing approach that controls hidden-layer activation patterns to enable reliable neuron removal while maintaining stable performance.
\name operates directly on neuron activations rather than on weight statistics, shaping inactivity patterns through activation-aware fine-tuning.
Building on ideas from energy-aware training and activation-manipulation techniques, \name leverages a differentiable regularization mechanism that can both suppress unnecessary activations and re-stimulate remaining neurons.
As a result, \name induces structured sparsity that can be effectively exploited for pruning, while preserving the expressive capacity of the pruned network.
Empirical evaluations on ResNet18 and VGG16 across three datasets show that \name achieves competitive pruning performance with strong accuracy-compression trade-offs, often matching or surpassing baseline methods in FLOPs reduction or accuracy retention.
\end{abstract}

\keywords{
Sparsity Pruning \and
Network Level Pruning \and
Adjustment.}

\section{Introduction}
\label{sec:introduction}
Deep Neural Networks (DNNs) have become core components of modern systems, enabling advances in application domains such as medical imaging~\cite{shen2017deep}, autonomous driving~\cite{grigorescu2020survey}, and virtual assistants~\cite{xu2017new}.
Despite their strong predictive performance, the high computational and energy costs of such models limit deployment in resource-constrained environments.
As a result, reducing inference-time computational cost, in terms of both FLOPs and energy consumption, has become a critical requirement for practical deployment.
Pruning techniques address this challenge by simplifying over-parameterized networks while preserving predictive performance~\cite{castellano1997iterative}.
However, aggressive pruning may cause irrecoverable accuracy degradation, making the compression-performance trade-off particularly delicate.

In this work, we show that neuron activation patterns can be explicitly controlled during training and leveraged as a principled signal for structured pruning.
Our study focuses on vision DNNs, where structured pruning is especially effective, while alternative compression strategies such as quantization are commonly preferred for large language models.
Recent studies support this perspective by demonstrating that neuron activation patterns can be deliberately manipulated during optimization~\cite{cina2025energy, lazzaro2023minimizing}. However, these approaches primarily targeted energy reduction or activation-density control, rather than leveraging activation manipulation as a direct signal for structured pruning.

Motivated by these results, we propose \name, an \texttt{A}ctivation-\texttt{D}riven Neuron \texttt{P}runing framework that explicitly controls hidden-layer activation patterns to enable reliable and structured neuron removal in DNNs.
Rather than operating on weight statistics, \name acts directly on neuron activations through dedicated fine-tuning.
By shaping activation patterns during training, \name induces neuron inactivity, making structural removal safe and reliable.
To translate activation sparsity into effective model compression, \name integrates an iterative pruning scheme that progressively removes inactive neurons.
Within this framework, we also propose a structured pruning algorithm, termed \emph{Thresholded APoZ}, built upon the Average Percentage of Zeros (APoZ) criterion~\cite{hu2016network}.
By removing neurons whose inactivity exceeds a predefined threshold, the method provides explicit control over the trade-off between model size, computational cost, and predictive performance, while activation-aware adjustment re-stimulates and stabilizes the pruned architecture.

We empirically evaluate our approach on two CNN architectures, VGG16~\cite{simonyan2014very} and ResNet18~\cite{he2016deep}, across three datasets: GTSRB~\cite{Houben2013GTSRB}, CIFAR-10~\cite{krizhevsky2009learning}, and SVHN~\cite{netzer2011reading}.
Results show that \name achieves comparable or better performance than two state-of-the-art pruning methods, i.e., Network Slimming~\cite{liu2017learning} and LAMP~\cite{Lee2021LAMP}, in terms of accuracy retention and FLOPs reduction.
\section{Related work}
Several approaches have addressed the redundancy of DNNs through pruning strategies that remove parameters or neurons with limited impact on the final prediction~\cite{NIPS2013_7fec306d}.
Among existing techniques, magnitude-based approaches rely on local importance measures defined on weights or neurons to guide pruning~\cite{chauvin1988back,weigend1991back,weigend1991generalization}, yielding smaller architectures with limited performance degradation when starting from over-parameterized networks.
Han et al.~\cite{han2015learning} propose a pruning framework in which weights below a given threshold are eliminated, using $\ell_1$ and $\ell_2$ norms as regularization terms to encourage sparsity.
Hu et al.~\cite{hu2016network} introduce the Average Percentage of Zeros (APoZ), which measures the fraction of zero activations in feature maps as an indicator of neuron redundancy.
Network Slimming~\cite{liu2017learning} further enforces channel-level sparsity by applying $\ell_1$ regularization to the scaling factors of batch normalization (BN) layers. While effective and easy to deploy, this approach is limited to architectures that include BN layers.
Along this line of work, Lee et al.~\cite{Lee2021LAMP} propose Layer-Adaptive Magnitude-based Pruning (LAMP), an importance score that rescales weight magnitudes by accounting for their relative importance within each layer.
By normalizing weight saliency across layers, LAMP enables more balanced pruning decisions and improves compression effectiveness.
Complementary to these approaches, the Lottery Ticket Hypothesis~\cite{frankle2018lottery} shows that dense networks contain smaller subnetworks capable of matching or exceeding the accuracy of the original model, but does not provide a concrete mechanism for identifying them.
\section{Methodology}
\label{sec:methodology}
In this section, we introduce \name, a structured \texttt{A}ctivation-\texttt{D}riven Neuron \texttt{P}runing framework designed to reduce the computational cost of DNNs by shaping hidden-layer activation patterns.
The idea behind \name is to make redundancy observable by acting directly on neuron activations, inducing systematic inactivity that identifies neurons contributing marginally to the forward computation and can therefore be safely removed.
Crucially, the same activation-aware mechanism can also be applied in the opposite direction, encouraging the remaining neurons to actively participate in the computation after pruning.
This bidirectional control allows \name to expose redundancy while stabilizing the pruned architecture.
Overall, \name combines three tightly coupled components:
(i) a structured pruning strategy based on neuron activation patterns,
(ii) an activation-aware fine-tuning mechanism supporting both pruning and stabilization, and
(iii) an iterative framework that integrates these components to progressively compress the network while preserving performance.

\smallskip

\myparagraph{Structured pruning strategy.}
\name performs structured neuron removal based on activation patterns induced by activation-aware training.
To this end, we propose a structured pruning algorithm, called \emph{Thresholded APoZ}, which identifies and removes redundant neurons according to their degree of inactivity.
The method builds upon the Average Percentage of Zeros (APoZ) criterion introduced by Hu et al.~\cite{hu2016network}, which measures how often a neuron outputs zero after the ReLU non-linearity. Neurons with high APoZ values exhibit low activation frequency and can therefore be safely removed.
For each ReLU layer, neurons whose APoZ exceeds a predefined threshold $\tau$ are structurally pruned, translating activation sparsity into a reduced model with fewer parameters and FLOPs.
The corresponding pruning procedure is reported in Alg.~\ref{alg:thresholded_apoz}.

\begin{algorithm}[tb]
\scriptsize
\DontPrintSemicolon
  \KwInput{$\mathbf{w}$, model parameters; $\mathcal{V}$, reference set; $\tau$, APoZ threshold.}
  \KwOutput{$\mathbf{w}_{\mathrm{pr}}$, pruned parameters}
  $\mathbf{w}_{\mathrm{pr}} \leftarrow \mathbf{w}$\;
  \For{$l \in \texttt{Layers}(\mathbf{w})$}{
        \If{$l$ is a ReLU layer}{
             $\mathbf{u} \leftarrow \text{APoZ}(l, \mathcal{V})$\;
             \For{each neuron $j$ in $l$}{
                    \If{$u_j > \tau$}{
                        mark neuron $j$ for removal\;
                    }
                }
           $\mathbf{w}_{\mathrm{pr}} \leftarrow \texttt{trim}(\mathbf{w}_{\mathrm{pr}})$\;
        }
    }
    \KwRet{$\mathbf{w}_{\mathrm{pr}}$}
\caption{\texttt{prune} function (Thresholded APoZ).}
\label{alg:thresholded_apoz}
\end{algorithm}

\smallskip

\myparagraph{Activation-aware pruning step.}
\name builds on the observation that hidden-layer activation patterns can be explicitly manipulated to control redundancy and guide structured pruning.
Early evidence of this behavior was provided by Cinà et al.~\cite{cina2025energy}, who introduced \emph{sponge training} and showed that a differentiable approximation of neuron activity can be optimized to deliberately increase the number of firing neurons.
Subsequent work, such as Energy-Aware Training (EAT)~\cite{lazzaro2023minimizing}, demonstrated that the same mechanism can be leveraged in the opposite direction to promote sparse representations and reduce inference-time energy consumption.
In \name, pruning and activation-aware fine-tuning are unified within a single optimization step.
Rather than treating pruning and training as separate phases, each step first applies structured pruning and then performs activation-aware fine-tuning on the resulting network. As a result, both sparsification and adjustment operate on an already pruned architecture, while differing only in how neuron activations are regulated during fine-tuning.
Formally, let $\mathcal{D}$ denote the training set, $\mathcal{L}$ the empirical risk minimization loss (e.g., cross-entropy), and $f$ a neural network parameterized by $\mathbf{w} \in \mathbb{R}^{m}$.
Following~\cite{cina2025energy}, we introduce an auxiliary differentiable term $E$ that provides a smooth surrogate of the $\ell_0$ norm of hidden activations, enabling gradient-based control over activation density.
Let $\phi_k(\mathbf{x},\mathbf{w}) \in \mathbb{R}^{d_k}$ denote the activation vector of the $k$-th hidden layer, for $k=1,\ldots,H$. Accordingly:
\begin{equation}
E(\mathbf{x}, f, \mathbf{w}, \sigma)
=
\sum_{k=1}^{H}
\sum_{j=1}^{d_k}
\frac{\phi_{k,j}(\mathbf{x},\mathbf{w})^2}
{\phi_{k,j}(\mathbf{x},\mathbf{w})^2+\sigma},
\label{eq:activation_energy}
\end{equation}
where $H$ denotes the number of hidden layers and $\sigma$ controls the smoothness of the approximation, trading off approximation accuracy and optimization stability.
The resulting activation-aware objective is defined as:
\begin{equation}
\textstyle
\min_{\mathbf{w}} \;
\sum_{(\mathbf{x},y)\in\mathcal{D}} \mathcal{L}(\mathbf{x},y,\mathbf{w})
\;-\;
\lambda \sum_{(\mathbf{x},y)\in\mathcal{D}} E(\mathbf{x}, f, \mathbf{w}, \sigma),
\label{eq:activation_objective}
\end{equation}
where $\lambda \in \mathbb{R}$ controls both the strength and the direction of the activation regularization.
Depending on the sign of $\lambda$, the same objective induces two distinct regimes:
\begin{itemize}
    \item \texttt{Sparsify} ($\lambda < 0$): neuron activity is penalized, promoting sparse hidden representations and exposing redundancy for pruning;
    \item \texttt{Adjust} ($\lambda > 0$): neuron activity is encouraged, stabilizing the pruned network and restoring expressive capacity.
\end{itemize}
When $\lambda = 0$, Eq.~\eqref{eq:activation_objective} reduces to standard fine-tuning driven solely by the task loss.
The combined activation-aware pruning step is summarized in Alg.~\ref{alg:activation_prune}.

\begin{algorithm}[tb]
\scriptsize
\DontPrintSemicolon
  \KwInput{$\mathcal{D}$, training set; $\mathcal{V}$, reference set; $\mathbf{w}$, model parameters;
  $\tau$, APoZ threshold; $\lambda$, activation coefficient; $K$, fine-tuning steps; $\sigma$, approximation parameter.}
  \KwOutput{$\mathbf{w}_{\mathrm{best}}$}

  $\mathbf{w}_{\mathrm{pr}} \leftarrow \texttt{prune}(\mathbf{w}, \mathcal{V}, \tau)$\;
  $\mathbf{w}^{(0)}_{\mathrm{ft}} \leftarrow \mathbf{w}_{\mathrm{pr}}$\;

  \For{$i = 1, \dots, K$}{
        \For{$(\mathbf{x}, y) \in \mathcal{D}$}{
            $\mathbf{g} \leftarrow \nabla_{\mathbf{w}}\mathcal{L}(\mathbf{x},y,\mathbf{w}^{(i-1)}_{\mathrm{ft}})
            \;-\; \lambda \nabla_{\mathbf{w}} E(\mathbf{x}, f, \mathbf{w}^{(i-1)}_{\mathrm{ft}}, \sigma)$\;
            $\mathbf{w}^{(i)}_{\mathrm{ft}} \leftarrow \mathbf{w}^{(i-1)}_{\mathrm{ft}} - \alpha \mathbf{g}$\;
        }
    }
    \KwRet{$\texttt{best}(\mathbf{w}^{(0)}_{\mathrm{ft}}, \dots, \mathbf{w}^{(K)}_{\mathrm{ft}})$}
\caption{\texttt{activation\_prune} step.}
\label{alg:activation_prune}
\end{algorithm}

\smallskip

\myparagraph{Iterative scheme.}
Inspired by the approach in \cite{castellano1997iterative}, \name applies the activation-aware pruning step over $N$ iterations, progressively compressing and adapting the network.
Each iteration consists of two consecutive calls to \texttt{activation\_prune} with opposite activation regimes: a \texttt{Sparsify} step followed by an \texttt{Adjust} step.
The sparsification step employs an activation coefficient $\lambda_t^{\texttt{S}}<0$, which suppresses neuron activity and exposes redundancy for structured pruning.
It is immediately followed by an adjustment step using a coefficient $\lambda_t^{\texttt{A}}>0$, which re-stimulates the remaining neurons and stabilizes the pruned architecture.
In both cases, structured pruning is executed at the beginning of the call (Alg.~\ref{alg:activation_prune}), while the sign of $\lambda$ determines whether the subsequent fine-tuning suppresses or enhances hidden-layer activations.
To control the strength of this bidirectional activation regularization over time, we introduce a $\gamma$-BidirectionalSchedule.
We index the schedule at the iteration level, where each iteration $t$ comprises exactly one sparsification step and one adjustment step.
The geometric factor $\gamma^{t-1}$ therefore represents a shared decay applied to both activation regimes at iteration $t$.
Let $\lambda_0<0$ denote the initial sparsification strength and $\gamma\in(0,1)$ a geometric damping factor. Under this schedule, the activation coefficients at iteration $t$ are computed as:
\begin{equation}
\label{eq:gamma_bidirectional_schedule}
\lambda_t^{\texttt{S}} = \lambda_0\,\gamma^{\,t-1},
\qquad
\lambda_t^{\texttt{A}} = -\left(1-\gamma^2\right)\lambda_t^{\texttt{S}},
\end{equation}
where $\lambda_t^{\texttt{S}}<0$ induces sparsification, while $\lambda_t^{\texttt{A}}>0$ provides a paired adjustment step whose magnitude decays consistently with the same factor $\gamma$.
As $t$ increases, the magnitude of both coefficients progressively decreases, shifting the optimization from aggressive sparsification toward mild adjustment and, eventually, standard fine-tuning.
When the magnitude of an activation coefficient falls below a threshold $\varepsilon>0$ (i.e., $|\lambda|<\varepsilon$), it is set to zero, transitioning the optimization to standard fine-tuning without activation regularization.
The complete iterative pruning scheme driven by the $\gamma$-BidirectionalSchedule is summarized in Alg.~\ref{alg:schema_pruning}.

\begin{algorithm}[tb]
\scriptsize
\DontPrintSemicolon
\KwInput{$\mathbf{w}$, model parameters; $\mathcal{D}$, training set; $\mathcal{V}$, reference set;
$\tau$, APoZ threshold; $N$, iterations; $K$, fine-tuning steps; $\sigma$, approximation parameter;
$\lambda_0<0$, initial coefficient; $\gamma\in(0,1)$, damping factor; $\varepsilon>0$, stop threshold.}
\KwOutput{$\mathbf{w}$, pruned parameters}

\SetKwFunction{Thr}{Thr}
\SetKwProg{Fn}{Function}{}{end}
\Fn{\Thr{$x,\varepsilon$}}{
    \eIf{$|x| < \varepsilon$}{
        \KwRet $0$\;
    }{
        \KwRet $x$\;
    }
}

\For{$t = 1, \dots, N$}{
    $\lambda_t^{\texttt{S}} \leftarrow \Thr(\lambda_0\,\gamma^{t-1},\varepsilon)$\;
    $\mathbf{w} \leftarrow \texttt{activation\_prune}(\mathcal{D},\mathcal{V},\mathbf{w},
    \tau,\lambda_t^{\texttt{S}},K,\sigma)$\
    \tcp*[r]{\texttt{Sparsify} $(\lambda_t^{\texttt{S}}\le 0)$}

    \BlankLine

    $\lambda_t^{\texttt{A}} \leftarrow \Thr\!\left(-\left(1-\gamma^2\right)\lambda_t^{\texttt{S}},\varepsilon\right)$\;
    $\mathbf{w} \leftarrow \texttt{activation\_prune}(\mathcal{D},\mathcal{V},\mathbf{w},
    \tau,\lambda_t^{\texttt{A}},K,\sigma)$\
    \tcp*[r]{\texttt{Adjust} $(\lambda_t^{\texttt{A}}\ge 0)$}
}
\KwRet{$\mathbf{w}$}
\caption{\texttt{A}ctivation-\texttt{D}riven Neuron \texttt{P}runing (\name).}
\label{alg:schema_pruning}
\end{algorithm}
\section{Experiments}
\label{sec:experiments}
In this section, we evaluate the effectiveness of \name in terms of accuracy, FLOPs, and parameter count, and compare it with state-of-the-art methods.
\subsection{Experimental Setup}
\label{subsec:setup}
\myparagraph{Datasets.} We evaluate our method on three datasets with different characteristics to assess its effectiveness across diverse contexts.
CIFAR-10 consists of $60{,}000$ RGB images of size $32\times32$ evenly distributed across $10$ classes, with $50{,}000$ training and $10{,}000$ test samples.
SVHN contains $99{,}289$ RGB digit images of size $32\times32$ over $10$ classes, split into $73{,}257$ training and $26{,}032$ test samples.
GTSRB comprises $60{,}000$ RGB traffic sign images across $43$ classes and is highly class-imbalanced. Following~\cite{Houben2013GTSRB}, we use $39{,}209$ samples for training and $12{,}630$ for testing, with images resized to $32\times32$ pixels and augmented via random cropping and rotation.

\smallskip

\myparagraph{Models and training phase.}
We evaluate \name on VGG16~\cite{simonyan2014very} and ResNet18~\cite{he2016deep}, trained on the datasets mentioned above.
All models are trained from scratch for $100$ epochs using stochastic gradient descent (SGD) with momentum $0.9$, weight decay $5\times10^{-4}$, and a batch size of $512$, together with an exponential learning rate scheduler (initial LR $0.1$, decay $0.95$).
An exception is ResNet18 on CIFAR-10, for which we adopt a two-phase training strategy with $10$ warm-up epochs using OneCycleLR (max LR $0.1$), followed by $200$ epochs with a CosineAnnealingLR scheduler.
These trained models serve as the starting point for all pruning methods considered in our evaluation.

\smallskip

\myparagraph{Pruning Setup.}
We compare \name with two representative pruning methods implemented in Torch-Pruning~\footnote{\url{https://github.com/VainF/Torch-Pruning/tree/v0.2.8}}, namely Network Slimming (NS)~\cite{liu2017learning} and LAMP~\cite{Lee2021LAMP}, using their official implementations and default or recommended configurations.
All methods are evaluated under an iterative pruning protocol with $N=25$ iterations. At each iteration, the model is fine-tuned to induce or reinforce sparsity, pruned, and then fine-tuned again to recover performance. For \name, each iteration consists of a sparsify step followed by an adjust step, both trained for $K=50$ epochs, with the $\gamma$-BidirectionalSchedule controlling activation regularization across different networks and datasets.
For Torch-Pruning baselines requiring an explicit sparsification phase, we follow the framework recommendations by fine-tuning for one third of the pruning-iteration budget. Accordingly, the model is trained for $K/3=16$ epochs to induce sparsity, then pruned, and finally fine-tuned for $K=50$ epochs to recover accuracy. We refer to this configuration as \NS.
To ensure a budget-matched comparison with \name, we also introduce an extended version of Network Slimming (\ENS), where the pre-pruning sparsification phase is increased to $K=50$ epochs, matching the sparsification budget of \name, while keeping the post-pruning recovery fixed to $K=50$ epochs.
For all Torch-Pruning baselines, we adopt structured channel pruning with a global target sparsity of $0.5$, which corresponds to the default setting of the framework and provides a good trade-off between compression and accuracy. Across all experiments, we employ the same optimization strategy and training hyperparameters, using SGD with momentum, a fixed learning rate of $0.01$, batch size $512$, and exponential learning-rate scheduling during fine-tuning.

\smallskip

\myparagraph{Evaluation Metrics.}
To evaluate the effectiveness of pruning across iterations, we consider three performance measures: classification accuracy, the number of floating-point operations (FLOPs) and the number of parameters.
Accuracy is used to assess predictive performance, while FLOPs and parameter count quantify the computational and structural complexity of the pruned networks.
FLOPs and parameters are computed using Microsoft's NNI toolkit~\footnote{\url{https://github.com/microsoft/nni}}.
As a selection criterion for the quantitative results reported, we retain, for each method, the pruned model achieving the largest or comparable FLOPs/parameter reduction while limiting the accuracy drop to at most $10\%$ with respect to the unpruned baseline. This criterion reflects a practical trade-off between compression and predictive performance. Its validity is further supported by the pruning curves reported in the plots, which illustrate the evolution of accuracy and FLOPs across pruning iterations.

\subsection{Experimental results}
\label{subsec:results}
In this section, we first provide a quantitative comparison of \name against representative pruning baselines across datasets and architectures. We then analyze the role of the \texttt{Sparsify} and \texttt{Adjust} phases, highlighting their impact on activation patterns and iterative-pruning stability.

\smallskip

\begin{figure}[tb]
    \centering
    \includegraphics[width=.85\textwidth]{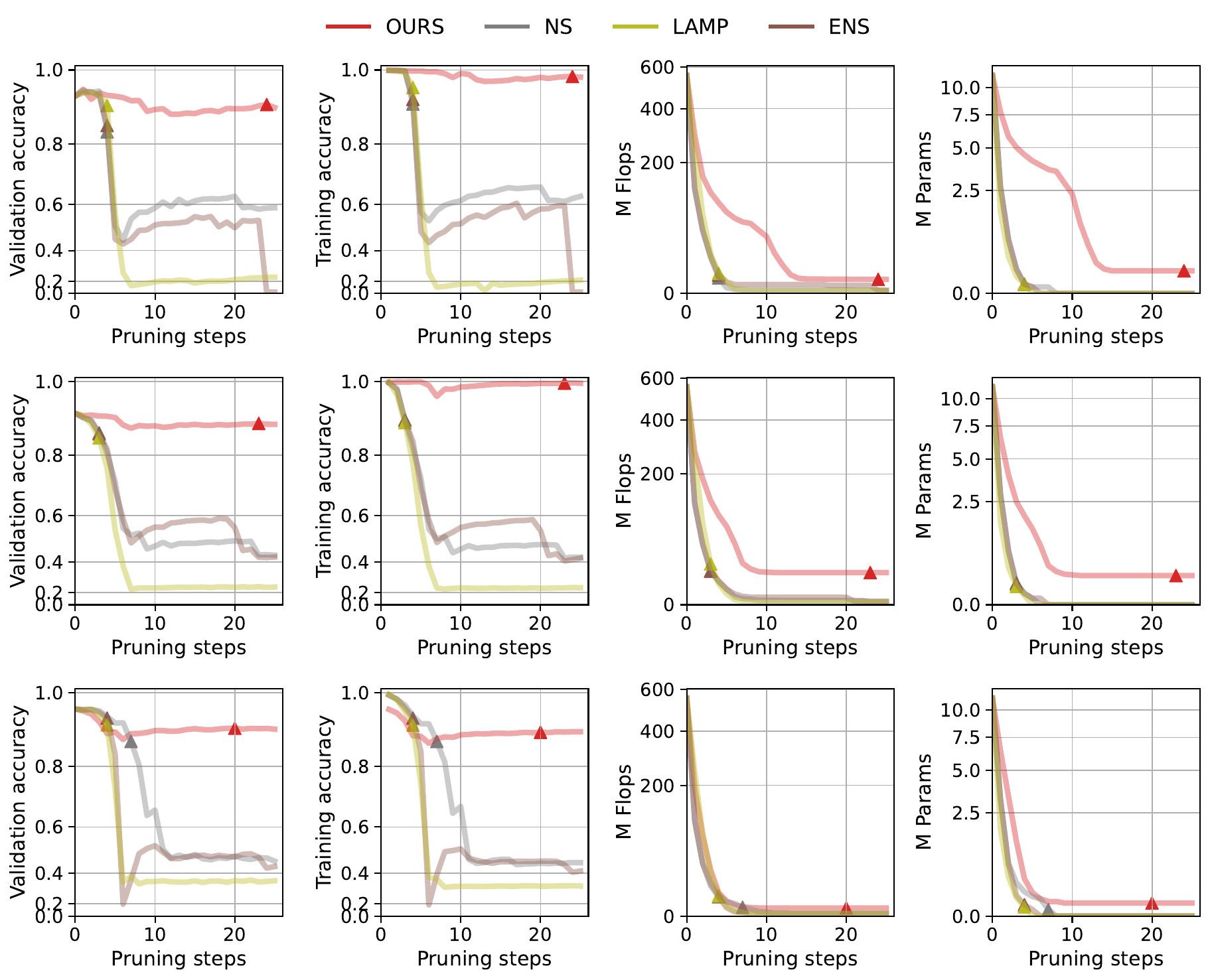}
    \caption{Comparison of the pruning results on ResNet18 between \name (OURS), Network Slimming (\NS), Extended Network Slimming (\ENS) and \LAMP. GTSRB (first row), CIFAR-10 (second row) and SVHN (third row).}
    \label{fig:comp-resnet18}
\end{figure}

\begin{figure}[tb]
    \centering
    \includegraphics[width=.85\textwidth]{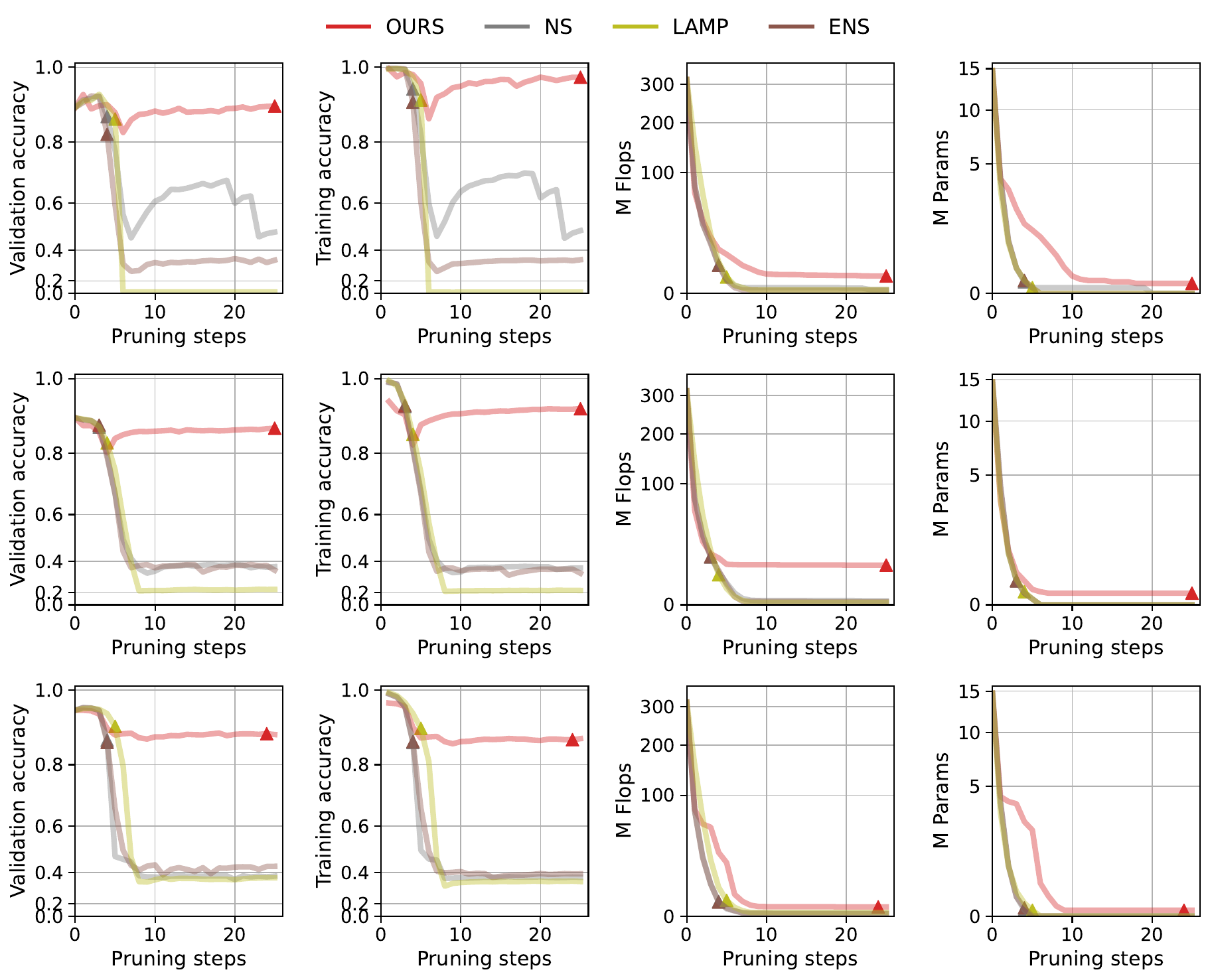}
    \caption{Comparison of the pruning results on VGG16 between \name (OURS), Network Slimming (\NS), Extended Network Slimming (\ENS) and \LAMP. GTSRB (first row), CIFAR-10 (second row) and SVHN (third row).}
    \label{fig:comp-VGG16}
\end{figure}

\myparagraph{Comparisons between methods.}
Tab.~\ref{tab:summary-comp} reports a comparison of the considered pruning methods across datasets and network architectures. For each setting, \CleanNet denotes the unpruned model trained from scratch and used as a reference.
For each pruning method, we report two configurations: (i) a one-shot setting, corresponding to a single pruning step, and (ii) an iterative setting with up to $N=25$ pruning iterations.
In the one-shot configuration, all methods preserve high predictive performance, confirming that a single structured pruning step can already remove a significant amount of redundancy.
In this regime, \name consistently achieves competitive accuracy across all datasets while providing meaningful FLOPs reductions.
This behavior is particularly evident for VGG16 on GTSRB and CIFAR-10, where \name attains strong compression with negligible accuracy loss.
In the iterative setting, differences among pruning strategies become evident. Different methods may select models at different pruning iterations, according to the criterion defined in Sec.~\ref{subsec:setup}. This behavior is empirically supported by the pruning curves in Figs.~\ref{fig:comp-resnet18} and~\ref{fig:comp-VGG16}.
In this scenario, \name achieves competitive FLOPs reductions while attaining higher final accuracy than competing methods. Notably, \name sustains a large number of pruning iterations before a significant accuracy degradation occurs, highlighting its robustness under iterative pruning. This behavior can be attributed to the scheduled control of the activation regularization through the $\gamma$-BidirectionalSchedule (see Sec.~\ref{sec:methodology}), which progressively attenuates the magnitude of the activation coefficient $\lambda$ across pruning iterations. As $\lambda$ decays to zero, the optimization naturally transitions to standard fine-tuning, enabling the network to stabilize without further perturbations.
\begin{table}[tb]
\centering
\scriptsize
\caption{Pruning comparison across datasets on ResNet18 and VGG16.
For each method, we report the selected pruned model obtained within 25 pruning iterations (It.). 
Accuracy (Acc.) is reported in \%; FLOPs/Params are in millions.}
\label{tab:summary-comp}
\renewcommand{\arraystretch}{1.1}
\setlength{\tabcolsep}{3.2pt}
\begin{tabular}{@{}lcccccccccccc@{}}
\hline\hline

\multicolumn{13}{c}{\textbf{ResNet18}} \\
\hline
& \multicolumn{4}{c}{GTSRB} & \multicolumn{4}{c}{CIFAR-10} & \multicolumn{4}{c}{SVHN} \\
\cmidrule(lr){2-5}\cmidrule(lr){6-9}\cmidrule(lr){10-13}
& It. & Acc. & FLOPs & Params
& It. & Acc. & FLOPs & Params
& It. & Acc. & FLOPs & Params \\
\hline
\CleanNet & -  & 93.35 & 555.44 & 11.18 & -  & 91.75 & 555.42 & 11.16 & -  & 95.86 & 555.42 & 11.16 \\
\NS       & 1  & 94.85 & 128.33 & 2.68  & 1  & 90.62 & 119.95 & 2.88  & 1  & \textbf{95.67} & 106.38 & 3.21 \\
\ENS      & 1  & 94.23 & \textbf{128.25} & 2.68 & 1  & 90.65 & 120.06 & 2.89 & 1  & \textbf{95.67} & \textbf{106.25} & 3.21 \\
\LAMP     & 1  & 94.36 & 240.67 & \textbf{1.58} & 1  & 91.07 & 247.08 & \textbf{1.61} & 1  & 95.62 & 244.58 & \textbf{1.75} \\
\OURS     & 1  & \textbf{95.11} & 293.04 & 7.75 & 1  & \textbf{91.12} & 273.42 & 6.57 & 1  & 95.36 & 190.56 & 6.46 \\
\cdashline{1-13}
\NS       & 4  & 83.55 & 2.85  & \textbf{0.02} & 3  & 86.45 & 13.63 & 0.10 & 7  & 87.22 & 0.91 & \textbf{0.01} \\
\ENS      & 4  & 85.33 & 3.94  & \textbf{0.02} & 3  & 86.19 & 13.09 & 0.11 & 4  & \textbf{93.50} & 4.39 & 0.03 \\
\LAMP     & 4  & 90.83 & 4.71  & \textbf{0.02} & 3  & 85.05 & 19.49 & \textbf{0.08} & 4  & 91.71 & 4.78 & 0.02 \\
\OURS     & 24 & \textbf{91.09} & \textbf{2.34} & 0.12 & 23 & \textbf{89.05} & \textbf{12.07} & 0.20 & 20 & 90.81 & \textbf{0.76} & 0.04 \\

\hline\hline
\multicolumn{13}{c}{\textbf{VGG16}} \\
\hline
& \multicolumn{4}{c}{GTSRB} & \multicolumn{4}{c}{CIFAR-10} & \multicolumn{4}{c}{SVHN} \\
\cmidrule(lr){2-5}\cmidrule(lr){6-9}\cmidrule(lr){10-13}
& It. & Acc. & FLOPs & Params
& It. & Acc. & FLOPs & Params
& It. & Acc. & FLOPs & Params \\
\hline
\CleanNet & -  & 89.69 & 313.22 & 14.74 & -  & 89.95 & 313.20 & 14.72 & -  & 94.89 & 313.20 & 14.72 \\
\NS       & 1  & 91.73 & 79.44  & 3.96  & 1  & 89.40 & 76.78  & 4.18  & 1  & \textbf{95.59} & 75.49 & 3.88 \\
\ENS      & 1  & 91.01 & 79.47  & 3.96  & 1  & 89.45 & 76.90  & 4.18  & 1  & 95.53 & \textbf{75.36} & 3.87 \\
\LAMP     & 1  & 91.46 & 153.17 & \textbf{3.22} & 1  & \textbf{89.59} & 140.06 & 3.27 & 1  & 95.31 & 156.14 & \textbf{3.16} \\
\OURS     & 1  & \textbf{93.10} & \textbf{69.43} & 3.90 & 1  & 87.83 & \textbf{60.81} & \textbf{3.20} & 1  & 94.89 & 77.73 & 4.23 \\
\cdashline{1-13}
\NS       & 4  & 87.24 & 5.50  & 0.04 & 3  & 87.46 & 15.62 & 0.17 & 4  & 86.97 & 1.42 & \textbf{0.01} \\
\ENS      & 4  & 82.23 & 5.45  & 0.05 & 3  & \textbf{87.96} & 15.78 & 0.17 & 4  & 86.39 & 1.35 & 0.02 \\
\LAMP     & 5  & 86.56 & \textbf{1.84} & \textbf{0.01} & 4  & 83.02 & \textbf{6.16} & 0.05 & 5  & \textbf{90.68} & 1.68 & \textbf{0.01} \\
\OURS     & 25 & \textbf{90.08} & 2.08 & 0.03 & 25 & 87.14 & 10.77 & \textbf{0.04} & 24 & 88.72 & \textbf{0.58} & \textbf{0.01} \\

\hline\hline
\end{tabular}
\end{table}

\smallskip

\begin{figure}[h]
    \centering
    \includegraphics[width=.9\textwidth]{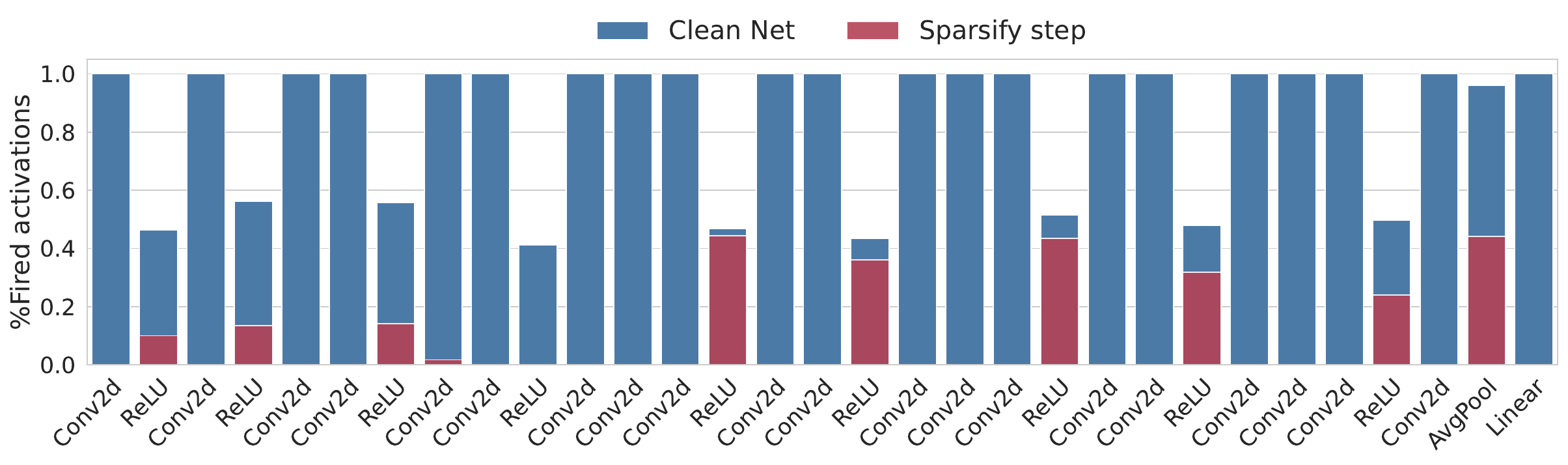}
    \caption{Example of the \texttt{Sparsify} step applied to ResNet18 on CIFAR-10.}
    \label{fig:sparsify-activations}
\end{figure}

\myparagraph{Sparsification.}
As described in Sec.~\ref{sec:methodology}, \name induces sparsity via the \texttt{Sparsify} phase of its iterative scheme (Alg.~\ref{alg:schema_pruning}), where a negative activation coefficient ($\lambda_t^{\texttt{S}}<0$) discourages hidden-layer activations while optimizing the task loss.
Fig.~\ref{fig:sparsify-activations} illustrates the effect of this mechanism on a ResNet18 trained on CIFAR-10, showing a substantial reduction in the fraction of active units across ReLU and pooling layers.
In particular, ReLU layers exhibit a markedly higher proportion of zero activations compared to the unregularized baseline, indicating that predictive capacity is progressively concentrated in a smaller subset of neurons.
Importantly, the amount of induced sparsity is not fixed a priori but is adaptively determined by the interaction between activation regularization and the training objective. As a result, different layers naturally converge to different sparsity levels, reflecting their relative importance within the network.
This activation-level sparsification directly facilitates subsequent structured pruning. Neurons with consistently low activation are effectively identified by the APoZ criterion and can be safely removed.

\smallskip

\begin{figure}[ht]
    \centering
    \includegraphics[width=.9\textwidth]{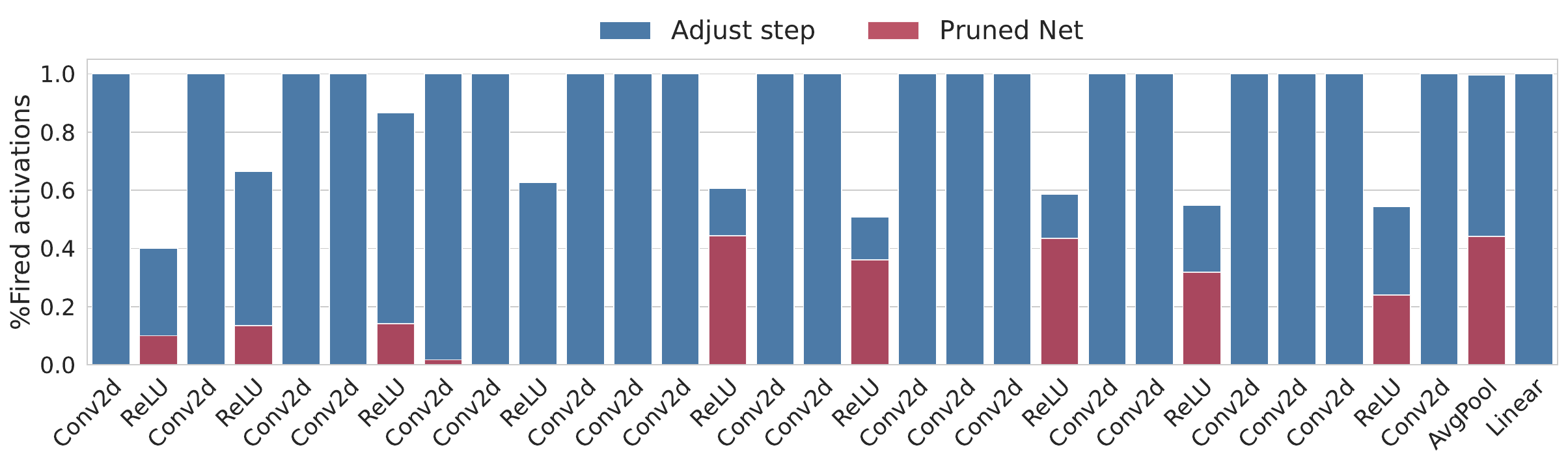}
    \caption{Example of the \texttt{Adjust} step applied to ResNet18 on CIFAR-10.}
    \label{fig:adjust-activations}
\end{figure}

\begin{figure}[!ht]
    \centering
    \includegraphics[width=.95\textwidth]{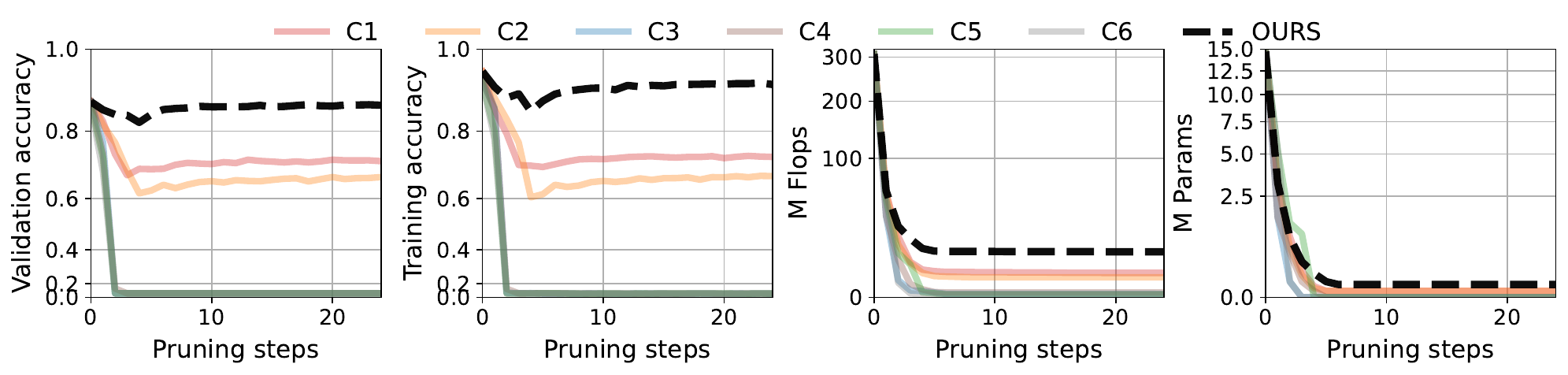}
    \caption{Effect of the \texttt{Adjust} step on training stability.
    Dashed black line indicates the model with the adjust step, while solid lines correspond to standard fine-tuning.
    \name with Thresholded APoZ ($\tau=0.9$) on CIFAR-10 using VGG16.}
    \label{fig:comp-fine-tuning-cifar10-vgg16}
\end{figure}

\myparagraph{Adjustment.}
Complementary to sparsification, \name counterbalances the induced inactivity through the \texttt{Adjust} phase of the iterative scheme (Alg.~\ref{alg:schema_pruning}), where a positive activation coefficient ($\lambda_t^{\texttt{A}}>0$) encourages the reactivation of the remaining neurons after pruning.
Fig.~\ref{fig:adjust-activations} illustrates the effect of this step on a pruned ResNet18 trained on CIFAR-10.
Compared to the sparsified model, the fraction of firing activations is restored across the network, particularly in the ReLU layers, indicating that the remaining neurons are effectively re-engaged in the forward computation.
Rather than negating sparsification, the adjust step consolidates it by ensuring that the reduced architecture operates in a stable and well-conditioned activation regime.
Crucially, the adjust step improves the robustness of the pruning process under multiple iterations.
Fig.~\ref{fig:comp-fine-tuning-cifar10-vgg16} compares a CIFAR-10 VGG16 model pruned using the complete \name scheme against variants in which the adjust step is replaced by standard fine-tuning.
In this experiment, the compared models (denoted as C1--C6 in Fig.~\ref{fig:comp-fine-tuning-cifar10-vgg16}) are obtained by varying the sparsification schedule, with initial activation coefficients $\lambda_0 \in \{-6,-9\}$ and geometric damping factors $\gamma \in [0.7,0.8]$.
While models trained without adjustment reach lower FLOPs, they exhibit unstable behavior and rapid accuracy degradation as pruning progresses.
In contrast, \name maintains consistent accuracy across iterations, preventing network collapse even under more aggressive sparsification schedules.
This confirms the role of the adjustment step as a stabilization mechanism that enables safe iterative pruning.

\section{Conclusions and Limitations}
\label{sec:conclusions}
In this work, we introduced \name, an activation-driven framework for neuron pruning that exposes redundancy by shaping hidden-layer activation patterns during fine-tuning. By combining activation-aware regularization with Thresholded APoZ and an iterative \texttt{Sparsify}/\texttt{Adjust} scheme, \name leverages controlled activation sparsity to achieve reliable structural compression while maintaining stability. Across datasets and architectures, our method achieves strong accuracy-compression trade-offs, while the $\gamma$-BidirectionalSchedule relaxes activation regularization to ensure a smooth transition to standard fine-tuning.

Despite these advantages, \name introduces additional hyperparameters for activation regularization and scheduling. Although the proposed hyperparameters enhance stability across iterations, their selection may affect the compression-performance trade-off. Developing adaptive or data-driven strategies for automatic tuning remains future work. Iterative pruning increases computational costs over one-shot approaches, and reducing this overhead remains challenging. Finally, our evaluation relies on empirical accuracy-compression thresholds, and more principled criteria for pruned-model assessment could strengthen the comparison among methods.

\subsubsection{Acknowledgment} This work is partially supported by (i) project ELSA - European Lighthouse on Secure and Safe AI funded by the European Union's Horizon Europe under the grant agreement No.~101070617,
(ii) projects SERICS (PE00000014) and FAIR (PE00000013) under the NRRP MUR program funded by the EU - NGEU, and
(iii) project FISA-2023-00128 funded by the MUR program ``Fondo italiano per le scienze applicate''.
Lastly, this work was carried out while Dario Lazzaro was enrolled in the Italian National Doctorate on Artificial Intelligence run by the Sapienza University of Rome in collaboration with the University of Genoa, funded by ``Unione europea-Next Generation EU,  Missione 4 Componente 1 CUP B53C23003580004''.

\bibliographystyle{unsrt}  
\bibliography{biblio_SP}

\end{document}